# Large Language Models on Social Robots: The Cost of Remote Placement and a Pre-Build Decision Procedure

**Zhiwu Yin[1],Jianbiao Dai[1,2*]**

[1] Netclass Technology Inc., Shanghai 200436, China, yinzhiwu@netclasstech.com
[2] School of Physics and Astronomy, Shanghai Jiao Tong University, Shanghai 200240, China
[*] Correspondence: daijianbiao@sjtu.edu.cn

**Abstract**

Between 2023 and 2026 social robotics adopted large language models by placing them off the device; this critical review asks what that placement cost in deployment, interaction, and evidence. It reads the literature for four things: where computation runs, how interaction fails, what affect is claimed against what is measured, and how strong the evidence is. The corpus converged on one architecture—speech recognition, a language model and speech synthesis chained through remote calls—so response time is a chain property, and reported failures concern timing, not comprehension. Affect is claimed as a competence but evidenced predominantly in how users perceive the robot; computation splits by function—perception typically on the robot, cognition off it. Relational claims rest on single-session evidence. None of this is hidden—reviews say so—yet no system paper here acts on it. On-device components are published, including a quantized 13-billion-parameter model answering in about one second on one GPU. Missing is not capability but the decision that places each part and reports its spending. The review offers a deployment framework assigning each capability a tier with costs, and an evaluation contract stating what each allocation owes readers. Adopting the contract needs nothing new but the vocabulary and form supplied here.

**Keywords:** large language models; social robots; companion robots; affective computing; on-device inference; edge deployment; critical review

## 1. Introduction

A social robot is defined less by what it can do than by where it is. It shares a room, a routine and often a bedroom with the person it is built for, and close proximity and sometimes long-term interaction are recurring design conditions in the field[1]. The desktop companion robot is the purest case of the form—sized to a desk or a shelf and realised as a low-cost platform[2]. The reviews that define the class agree on what sets it apart: a companion is characterised by the relationship it sustains rather than by the capability it offers[3], and the traits users attribute to such a device concern mind perception, anthropomorphism and animacy[4].

That promise has always depended on a technical bargain. A machine small enough to sit on a desk, and cheap enough to sell as a consumer device, cannot also carry the compute that would let it understand speech, read a face and hold a conversation. The bargain was resolved by a fixed repertoire of expressions[5]. What the device lost in capability it kept in the properties that made it a companion—it worked offline, it answered immediately, and it never sent anything anywhere. One recent study tracked households over six months and found their robots still in use long after novelty should have faded—capability-limited, expensive and plush, and still there; what kept them there was ritual and expectation repair, not any capability the robot had gained[6]. The same substitution runs through the design literature: a desk-sized pet robot that carries an Arduino and an ESP32-S3 and holds no model on the device, reaching one over the network[7], a laptop-mounted companion that reads posture from the built-in camera and answers with a gesture instead of a sentence[8] and a tutoring companion for children's arithmetic whose competence is a curriculum, not a conversation[9].

Large language models broke that bargain in the field's favour, on paper. A single model now covers reasoning and instruction following[10], and it rests on the Transformer architecture[11]. Between 2023 and 2026 social robotics absorbed the capability nearly whole. The field has begun to ask how its own methods should change in response to the integration of a language model into an embodied agent[12]; the architectures that resulted have since been surveyed for embodied agents[13] and for humanoid platforms[14]. That shift is visible in the literature this review assembles, where a model is now attached to a companion for older adults[15], a therapist's tool[16], a storyteller for children[17], a social interaction agent[18], a shop worker[19] and a social balloon companion[20]. It is so complete that the constraint the field once designed under—what a small device can compute by itself—no longer shapes the systems in this corpus.

Previous reviews have mapped this territory from different and largely separate perspectives. On the interaction side, the educational literature has been reviewed repeatedly: a meta-analysis of learning outcomes for social robots[21], a systematic review of social robots in higher education[22] and domain reviews of ageing in place[23], mental-health care[24], conversational training in dementia[25] and paediatric speech therapy[26] each characterise the interaction and the measured outcomes. The field's affective foundations have their own consolidated account[27]. The ethics of the anthropomorphism this literature depends on has been scoped for the agents themselves[28] and for the bystanders they expose[29], and the version children attribute to conversational agents reviewed separately[30]. Nearest to this review is a meta-study of more than 250 papers on what a language or vision-language model can replace inside a socially assistive robot, and what that integration risks[31]; it reads the adoption rather than what the adoption costs to run. These reviews supply the disciplinary canon. None of them, however, addresses the runtime: they treat the model as an application the robot hosts rather than as a constraint the robot is built around, and so none can say what adopting one cost the systems that did it. The framing is not itself new to robotics—cloud and edge robotics have made the placement of computation their organising problem for a decade, and Section 10 draws on their vocabulary—but it has not reached how the system papers examined here are reported.

This review asks four questions of the literature it assembles. Where does the computation run, and what does each placement cost the properties a companion robot is built for? How does the interaction fail, and what is the failure a failure of? What affect does a system claim, and what does it actually measure? Over what period is the evidence gathered, and what do the claims made of it assume? For each system examined here we recorded what it ran on, what it measured, what it reported and what its authors say went wrong. The corpus is assembled under a robot-vocabulary search that opens in 2019 (Section 2): the engineering literature that makes models small is indexed under different terms and is reached here only by citation chasing, so what follows is stated about this corpus rather than about the field. Six findings follow, and each is stated with the studies it rests on. The first and fourth answer the question about placement, the second the question about failure, the third the question about affect and the fifth the question about evidence; the sixth is what the literature already knows about all four.

First, the systems examined here converged on a single architecture, and its cost is structural: recognition, a model and synthesis, each reached by a remote call, so that the response time a user experiences belongs to the chain rather than to the model, and model improvement alone does not remove it. Second, the failures the literature reports are failures of that chain rather than of comprehension: the timing of a reply at one end, and at the other a fixed silence threshold that cuts off anyone who pauses mid-sentence. Third, the field claims an affective competence that it evidences only as the user's perception of the robot. Fourth, the computation is split by function rather than by device: the board on the robot drives sensing and actuation while the model runs on a workstation GPU or in a vendor's cloud. Fifth, the field measures first impressions and claims relationships, and the studies that did follow people over time show what the single-session design cannot see. Sixth, the diagnosis is already in the literature, and the system papers continue to ship the architecture the diagnosis criticises: the obstacle is not that the field does not know.

The contribution is therefore neither a catalogue nor a census. It is a reading of what the field built, an account of why the property it cared about most—a machine that is present, responsive and discreet—did not survive the upgrade and a design framework that makes the trade visible and decidable instead of implicit, and that states, in Section 10, the three predictions on which it could be shown wrong. The contribution is a decision the field's neighbours do not supply: a procedure that places each capability before a system is built and prices what each placement spends. Its by-product is a reporting convention—the placement of computation as a reportable quantity—and Section 9 shows that none of the standards those neighbours use asks for it.

Section 10 turns the diagnosis into a decision a practitioner can use: where each capability should run, what each placement spends and what a system built under it owes a reader. For a team choosing the hardware and the model for a specific companion product, this is the same decision stated in engineering terms—what the board must carry, what the network must carry, and what the datasheet and the evaluation must show—so the framework is meant to be applied before a system is built—which Section 10 now does once, on a system that does not yet exist.

Section 3 sets out the three literatures the review joins: social and companion robotics, affective computing and on-device inference. Sections 4 to 9 state the six findings with the studies they rest on. Section 10 turns them into a deployment framework and an evaluation contract. Sections 11 to 14 discuss the implications, state the limitations, set out a research agenda and conclude.

## 2. Materials and Methods

This is a critical review, not a systematic or scoping review, and it does not claim exhaustive identification. The literature was located by querying the Web of Science Core Collection, IEEE Xplore and the ACM Digital Library with one Boolean expression combining robot subject terms—desktop, companion, social and socially assistive robot—with capability terms: on-device, edge inference, quantization, NPU, small language model, LLM, memory bandwidth and KV cache. Terms were combined with OR within each group and the two groups with AND, so a record was retrieved only if it paired a robot term with a capability term. The search was restricted to English-language records from 2019 onward and the three export sets were retrieved on 22 September 2026. They returned 1442 records between them: 571 from the ACM Digital Library, 472 from IEEE Xplore and 399 from the Web of Science Core Collection, searched on the topic field for Web of Science, on the metadata and abstract for IEEE Xplore, and on the abstract and full text for the ACM Digital Library.

One asymmetry of that search shapes everything below: the engineering literature that makes models small is indexed under its own vocabulary—model compression, efficient inference, edge deployment—which does not co-occur with companion-robot subject terms, so the database arm returns the application-side literature almost exclusively and the system-side work discussed here was reached by citation chasing from those records. Work was retained when it integrates a language model into a social, companion or assistive robot, whether as a system, an evaluation or a study of use; syntheses, position papers and applications that adopt a model without studying it are cited as background but are not treated as primary evidence, and no finding below rests on them alone. Statements below about what the literature contains are statements about this corpus: the records the three exports returned, read in full where a full text was reachable and from the abstract where it was not. Work on telepresence, industrial collaboration and general-purpose assistants falls outside the boundary and is cited, where at all, as background rather than as evidence.

The records were screened by hand, in one pass, against that rule, and the review does not report a count-bounded flow: the exports return mostly application-side records, the set relied on was widened by citation chasing beyond them, and by later passes over the domain canon and the engineering vocabulary that added works the primary search had not reached; the exclusions were not tallied as they were made. Of the 1442 records, the works cited below are those the review relies on, a full text was read for 216 of them, and the remainder fell outside the boundary or adopted a model without studying it. What a reader can check is stated instead: the expression, the databases, their fields and the date window are given above, and the inclusion rule is given here. The count-bounded flow a systematic review would supply is not available, which is why the claims below are about this corpus. The set that results is also weighted toward conference proceedings, which Section 12 states and bounds.

Each finding rests on named studies, cited so that a reader can check the claim against the source, and each is a claim about how the field's systems work rather than a tally of how many mention a term. Where a number appears below it is a figure a study reported—measured where the study measured it and reported where it did not—a latency in seconds, a parameter count, a duration in weeks, and never a count of studies.

## 3. Background

Three literatures meet in this review, and each supplies vocabulary the later sections depend on. The first defines what a social or companion robot is and what it has been asked to be. The second supplies the affective vocabulary—perception, cognition (which the literature also calls reasoning) and expression—that it uses loosely and that this review needs precisely. The third is the deployment constraint: what it costs to run a language model where the user is.

### *3.1. Social and Companion Robots*

What separates a social robot from a tool is not task capability but the terms of the relationship. The field has settled on a distinction between the friend, the assistant and the butler that a robot companion might be; asked which they wanted, most users chose an assistant, a machine or a servant, and few a friend[32]. On that account, the robot incorporates an affective system—the affective half of the definition[33]. Socially assistive robotics narrows the field once more, to systems that deliver value through social interaction rather than readily quantifiable instrumental tasks[34]. A six-month empirical study points to the persistence in that definition: how a companion should behave across months and with whom—not within a single session[15]. A protocol for a systematic review of barriers and enablers for the older-adult case states what a companion needs to reach deployment as the question to be answered[35].

The desktop companion robot is the restrictive case of that definition: stationary or semi-stationary, sized to a desk and sustained rather than episodic in its presence. The form factor makes the deployment question unavoidable. A robot that shares a room cannot be intermittently unavailable, cannot send what it hears to a third party without changing the relationship, and cannot answer slowly without ceasing to be a conversational partner. Those three properties—availability, custody and timing—are the ones this review measures the literature against. Custody is what may leave the room and whose the record is: for a device that shares a bedroom, the audio of everything said in it. Devices built to that specification still appear in the literature, a laptop-mounted mirroring companion[8] and a desk-sized pet robot in the same tradition[7], but they are the exception, not the rule. Far more common is the desk robot built for a task, not for presence: a tutoring companion for children's arithmetic[9] is the shape most of the literature takes. This task-scoped, single-setting deployment is what the field's own reviews keep finding. The higher-education review reads 32 studies and organises them by educational context, embodiment, interaction design and reported outcome; the picture it draws is of short deployments attached to a defined task, not of companions held across a term[22].

### *3.2. Affective Computing and Anthropomorphism*

Affective computing is the study of systems that recognise, interpret and express emotion, and the three are not equally measurable. Two terms the literature runs together are kept apart here, as a working distinction: affect is the superordinate category—the states a robot might read, reason about or express—and emotion is a particular state within it, so a system can make a claim at the level of affect and evidence it with an instrument that measures only a perceiver's reading of an emotion. Its recognition half has matured into a measurement problem with its own literature: affect can be inferred from speech prosody and linguistic content, from facial expression, from physiological signals and from combinations of these. The field's instinct is to combine them, and the literature's own systems fuse audio and vision on a companion pet robot[36] or run facial and speech emotion recognition in a model light enough for the robot to carry[37], with multimodal fusion built into the core of their architectures[38]. One study in the literature is blunter about the limit: an internal state a system infers rather than elicits carries an uncertainty that adding modalities does not remove—an argument for asking instead of sensing more[39]. Its expression half is newer and less settled: what a robot should do with an inferred state—through speech, gesture, light or movement—remains a design question still being explored[40]. The social effect of an artificial expression has begun to be studied in its own right[41], and what transparency in it should mean is contested[42].

This matters because the state a robot infers and the state it should act on are not the same thing. Recent work distinguishes what a system can read off a user from what it would need to take that user's perspective[43].

The affective channel is load-bearing rather than decorative because users read a mind into an artefact that does not have one[44,45]. The literature's own study of anthropomorphism finds people attributing human uniqueness to a social robot, and finds the attribution depending on the person's circumstances as much as on the robot[46]; a study that manipulates framing and finds mind perception shifting accordingly reports the effect in a virtual but not a real-world environment[47]. A companion robot whose cues may encourage users to treat it as a social counterpart is therefore a risk the literature's ethics reviews now flag[28]. This is why the literature's affective claims are treated below as product claims, not accuracy figures.

### *3.3. Language Models and the Deployment Constraint*

A large language model changes what a social robot can say and, less obviously, what it must be measured against[48]. The capability that made the adoption irresistible is breadth: a single model covers dialogue, reasoning and instruction following, none of which had to be authored per robot—the systems that describe their own architecture say so explicitly[33]. Breadth has a cost: the model is large, stochastic and, in the configurations the field most often uses, remote. Work that makes such models smaller and cheaper is indexed under its own terminology—quantization, pruning, distillation and the runtime optimisations around them are the subject of a thirty-five-page survey of on-device language models[49]—and that literature is largely absent from the corpus this review assembles. Where the literature does reach it, compression appears as a detail of one component rather than as the enabler of a system: a study learns a much smaller model by knowledge distillation for a continuous-control behaviour[50], and the distillation literature as a whole is now surveyed with human-robot interaction as its case study[51]. The motivation for going local is stated in familiar terms—speech and gesture generated from a small local model are proposed precisely because the closed remote approach is infeasible under privacy and resource constraints[52].

The deployment constraint is therefore the axis on which the field's rhetoric and practice can be compared. Running inference locally, not remotely, removes the vendor from the privacy path[53]. For a companion robot this is a precondition of the home scenario, not an optional preference[54]. The work that has tried it shows the constraint is technical as well as ethical: a transformer accurate enough for natural-language understanding is not, by default, one an embedded board can run in real time[55], and emotion recognition for a companion robot has been demonstrated on edge hardware only with a purpose-built lightweight model[56]. Section 7 reports what the wider literature does with the same constraint.

## 4. The Architecture the Corpus Converged On

The systems examined here converged on one architecture, and its response time is a property of the architecture rather than of the model, though full-duplex speech-to-speech models shorten the chain[57].

The prevailing system is a chain: the user's speech is recognised, the transcript is passed to a language model with some persona or task instruction, the model's reply is synthesised, and the audio is played. It recurs across every application domain the literature covers. In education it is a lecture robot[58], a tandem language partner[59] and a reading companion for AI literacy[60]. In care it is a cognitive-health companion[61], a coach for community-dwelling older adults[62], an eldercare agent personalised through a language model[63] and a conversational agent piloted in dementia care at a nursing home[25]. In public and commercial space it is a museum guide[64], a sales assistant[65] and a shop worker[19]. A design study of robot personality customisation reports the same loop from the inside, varying personality while holding the model fixed[66]. What differs across those domains is what the robot is asked to do; what does not differ is the serial remote call. The stage the literature examines least is the last: where synthesis is reported at all it is reported as configuration—a voice identity, a hosted service, with only the playback local—and no study examined here measures the synthesis stage separately from the model that produced its content.

Outside those domains the loop is reported just as plainly, across a design space wide enough to make the point: a small social robot[67,68], a dementia-care agent[69], a companion for someone eating alone[70] and an indoor navigation assistant[71]. The same holds for a robot that co-writes a story with a user[72], a shoulder-mounted robot that facilitates reminiscence between two people[73] and a socially assistive robot studied for its dialogue behaviour in the wild[74]. Single-party and multi-party designs are covered alike[75–77], as are robots built for children with autism[78,79]. None of them reports a variant of the architecture: what changes is the application, the population and the embodiment, not where the computation is called from.

Two variants appear, and neither changes the structure. The first attaches a vision-language model to the perception stage rather than the dialogue stage, typically to describe a scene or read an expression before the language model is asked what to say about it. Instances are a robot annotating what it sees before it speaks[80], a shop worker whose situation descriptions come from a vision-language model[19] and a companion that reads intention before acting[81]. One study uses a vision-language model to select what the robot should attend to, and is explicit that the perception model runs remotely while the robot's own board handles interfacing[82]. The second routes the model's output through an orchestration layer that generates the robot's behaviour as a program rather than as text to be spoken. The instances are a behaviour tree that is generated and then adapted[83], a multi-agent layer that writes the robot's skills as code[84], an orchestrator that plans a robot-guided tour[85] and one that sequences non-verbal as well as verbal actions[86]. A design account argues for shaping the model's output through structured design rather than prompt engineering after the fact[87]. That second variant is the more interesting, because a generated program can be executed on the robot while the generation happens elsewhere—the only configuration in the literature in which the remote dependency is confined to a stage that is not time-critical.

Cutting across both, the model has spread past dialogue into every other function of the robot. It plans navigation and avoidance[88–90], reads vocal cues to resolve ambiguous instructions[91] and ranks the options a reinforcement-learning policy has proposed[92]. It stands in for a model of the human when none is available[93], mediates the exchange of sensitive health information between younger and older family members[94] and keeps a child's conversation on topic across turns[95]. And it judges whether a proposed action is socially appropriate before it is taken[96], generating the questions a museum robot asks[97] and an expressive robot gesture[98]. That breadth is the capability the field adopted, and it is the reason the deployment question is not merely a question about the dialogue module. Figure 1 draws the three-stage chain and marks, at each hop, whether it crosses the network.

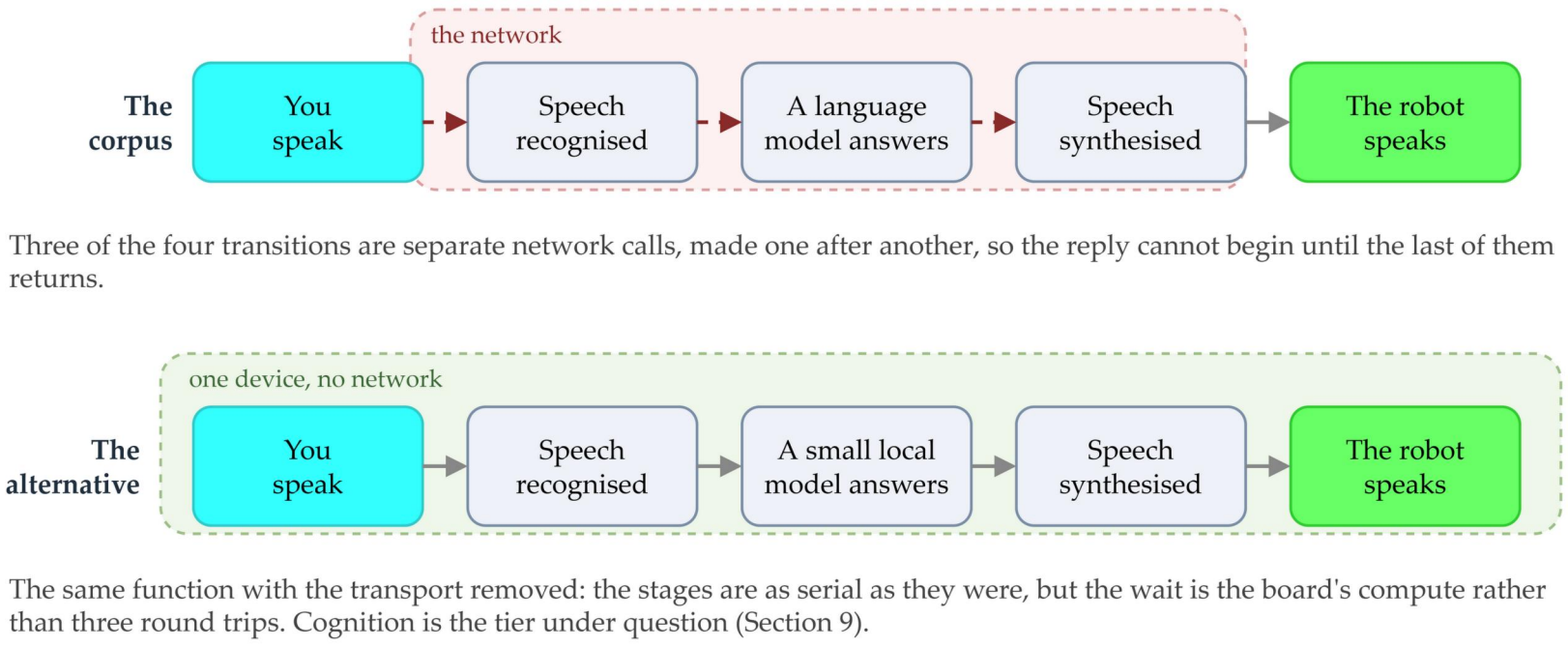

**Figure 1.** The cascade, and the same chain with the transport removed.

The chain's defining property is that its stages are serial and its calls are remote. Recognition, generation and synthesis each cross the network, and the user waits for the sum. Its cost is therefore additive and irreducible by model choice: a faster language model shortens one term of the sum. The near-universal adoption of this architecture in the corpus is the more striking because the remote dependency is not uniform across the chain. Perception and expression can both be local: a robot that recognises the words it needs onboard, with no network at all, was already a working design before the period this review covers, and synthesis is a rendering step the robot's own board can carry. What a conversational model could not have been in 2023 is local, and this review does not claim otherwise; what it claims is that the remote reliance was never confined to the tier that forced it, and that the literature moved perception and expression out along with cognition. Figure 1 sets the two side by side, so that the narrow claim can be read rather than argued.

A real-time speech-to-speech model changes one term of that structure without removing it. The speech-text foundation models that accept audio and emit audio in a single stream[57] collapse recognition, generation and synthesis into fewer round trips, or into none at all when the model is served locally. It does not remove the chain so much as hide it. The stages are still serial inside the model and the budget they spend still exists, but it is no longer legible to a reader: a system built on such a model reports one latency where this corpus reports three, and the endpointing policy disappears into the model's own turn detection rather than remaining a parameter a study sets and could state. The question this review asks does not go away; it moves inside the model, where the contract of Section 10 has even less purchase, because neither the tier the model runs on nor the trigger that hands a turn to the cloud is visible in the system's own reporting. A full-duplex model is therefore the harder case rather than the easier one: it is the direction that would make the literature's silence about placement permanent if the reporting convention is not adopted first. Served locally, it is also the clearest instance of the capability the framework is waiting for; served remotely, it is the chain with its joints sealed.

## 5. What Breaks: Timing and Turn-Taking

What breaks is the loop: the failures reported are of timing, not of comprehension.

Where authors measured the chain they measured seconds, on hardware ranging from a bench GPU to a vendor's service to a deployed robot in the field. A personalised vision-language system reports mean response times of 1.8 seconds for a 3-billion-parameter model and 4.2 seconds for a 10-billion-parameter variant, with a further 320 milliseconds contributed by the robot middleware's serialisation overhead alone[82]; the same term is the explicit target of a low-latency multimodal framework built for the Pepper robot[99]. A field trial of a shop-worker robot reports 2.83 seconds for action detection and 5.44 seconds for situation description from its cloud vision-language model, and states that the latter is too slow for smooth communication[19]. An ontology-backed companion reports response latency between 2 and 6 seconds and names it as a challenge to conversational fluency[100], and a deployment that offloads the heavy computation from the robot reports that doing so improves both the measured response time and the user's rating of the interaction[101]. A clinical robot's gesture pipeline shows an average delay of up to 1.5 seconds between the person's utterance and the generated gesture, depending on how the speech endpoint was detected[102].

Figure 2 collects those reported times by the architecture that produced them, against the interval within which a reply still reads as a reply. That interval is this review's synthesis rather than a threshold the corpus establishes: no study examined here varied the delay and located where a reply stops reading as one, and the range Section 10 draws on rests on two observations—a pause of more than two seconds recorded as a delay[103] and roughly ten seconds recorded as a failure of turn taking[104]. Neither source is a companion robot, so the band is used here as a conservative working range, not as a measured property of the class. The floor has an anchor outside the corpus as well: speakers in ordinary conversation close a turn in a few hundred milliseconds, with the modal gap near two hundred milliseconds[105], so a two-second reply is already an order of magnitude beyond the gap a listener is used to. What the band marks, then, is where a delay becomes visible, not where one becomes acceptable, and that research uses the same human turn gap and silence timeout as the reference against which a dialogue system's response timing is measured[106]. Each point in the figure is a single measurement a study reported, not a mean over studies, because the corpus shares no task, no hardware configuration and no measurement condition that would license pooling them.

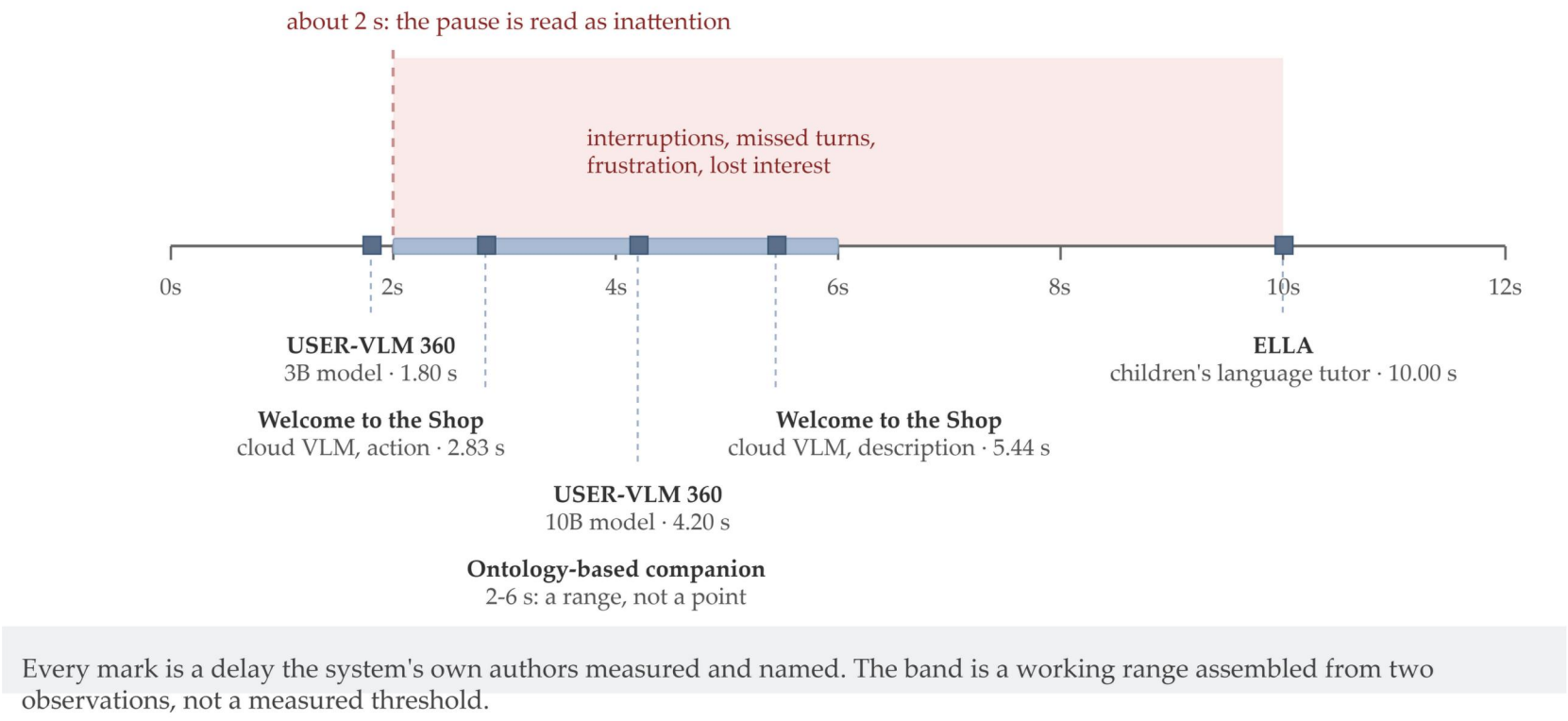

**Figure 2.** Reported response times by architecture. Each point is one study's measurement on its own hardware and task, so the values are not directly comparable. The two-to-ten-second interval is this review's heuristic for when a reply still reads as one, not a threshold the corpus measured: no study examined here varied the delay and located where a reply stops reading as one.

The consequence is documented rather than inferred, and it is not that the robot misunderstands. A children's language tutor reports roughly ten seconds between the child's speech and the reply, and records what follows: interrupted turn-taking, missed turns, and visible frustration and loss of interest[104]; the interaction between response time and the user's reading of the system has since been shown for anthropomorphism directly[107]. A cognitive-health deployment quotes a participant directly—'I'm impatient when I'm talking to someone [...] she's too slow'—after the response failed to appear on schedule[61]. An older study of a hotel robot records that responses were often delayed by more than two seconds after the customer stopped speaking[103], and a robot-wearable hand-off measures the delay it introduces at 2.89 s for the robot and 4.26 s for the watch[108]. The same complaint arrives from the participants. A field deployment's robot drew the participants' complaints of delay and non-response[109], and a trust study finds that cognitive trust forms early and affective trust develops over repeated interaction[110]. A cognitive robot's participants assumed it would understand them and were confused when it did not respond[111]. In each case the complaint the user voiced was about timing, not about a wrong answer. Recognition accuracy is a separate axis and one this review does not measure: work on real elderly-care conversation[112] and on lipreading as a recognition aid[113] both address it directly. Some of these accounts were read from abstracts, which report a failure more readily than the condition that produced it; they are worded here as what the studies report (Section 12).

The second failure sits at the other end of the loop and has nothing to do with the network. Deciding that a user has finished speaking is done with a fixed silence threshold, and a fixed threshold cannot distinguish a pause from a turn end. Turn ends are predicted in conversational systems from prosody, syntax and gaze rather than detected by a timer[106], so in this corpus the fixed threshold is a regression from established practice rather than an unsolved problem. An empathic-grounding study reports that the robot frequently interrupted users who paused during long contributions, because the threshold in the platform is constant[114], and an egocentric speech-filtering pipeline built specifically to permit interruption addresses the same problem from the engineering side[115]. A physiological-sensing deployment instead reports configuring its own timeout explicitly, at five seconds for no speech and eight hundred milliseconds for end of speech[116]. One study in the literature is devoted to the parameter itself, treating the pause in a user's utterance as something the robot must interpret rather than truncate[117], and turn transitions have since been predicted by a language model rather than detected by a timer[118].

The parameter is a design decision with a user-visible consequence and it is rarely reported as one. The literature makes the distinction itself: work classifying interaction breakdowns detects social interaction breakdown and user repair alongside technical failure, treating robot failure and other interaction errors as separately detectable classes[119,120]. The repair literature is largely about the conversational kind—robots that apologise, explain or hand the turn back[121,122]. A proactive robot in a retail setting reports the share of utterances initiated by non-verbal cues rather than spoken input, noting the limitation this poses for audio-only dialogue systems[123]. A small literature addresses exactly this problem, treating the interruption of a user mid-utterance as a failure to be modelled rather than a threshold to be tuned[124]. Only a few systems hold a conversational floor without cutting people off, and they are the ones that chose their delay deliberately and said so: a voice interface that defaults to a four-second window because the alternative was speaking over the user[125]. Figure 3 draws the two policies against the same turn: the fixed silence threshold the corpus runs[114,116] against the four-second window one system chose deliberately rather than inherited[125].

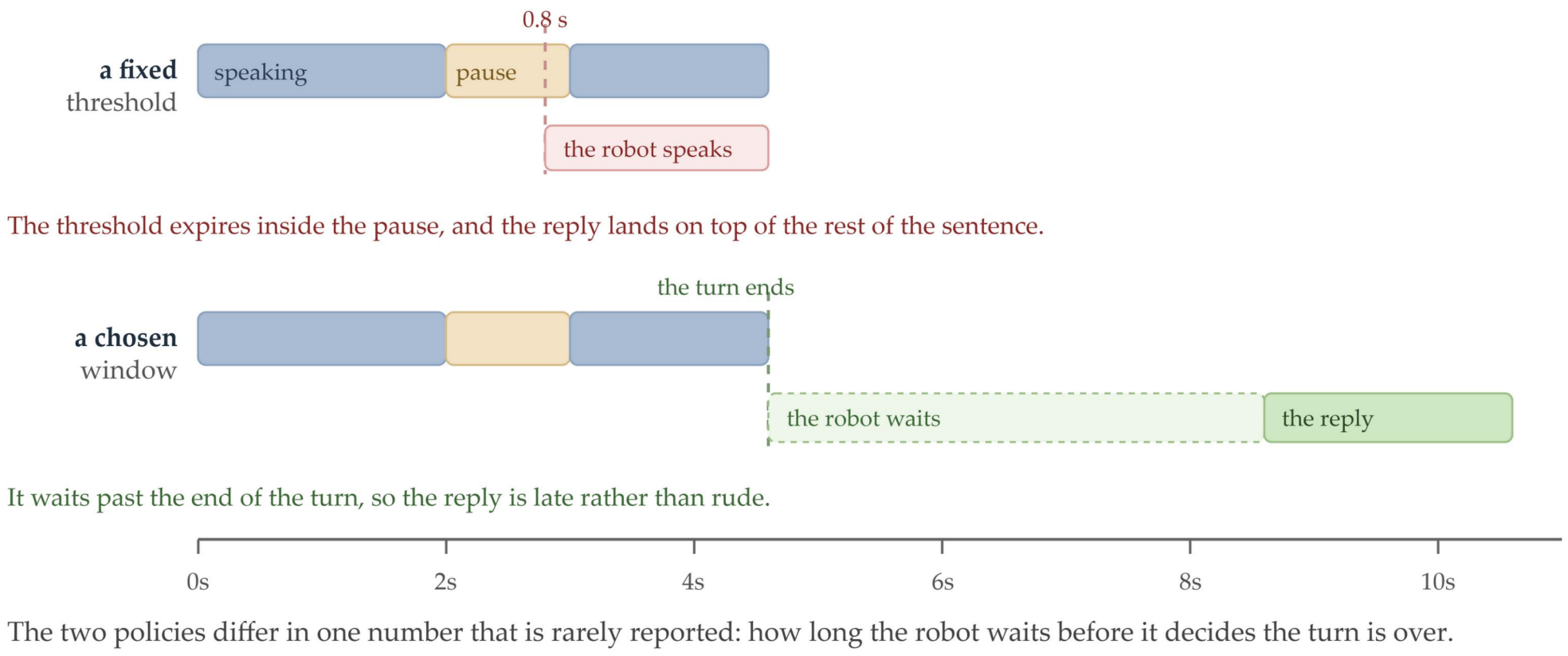

**Figure 3.** The turn clock.

# 6. Affective Claims and Affective Measurement

Affect is claimed as a capability of the system and measured as a perception of the user.

The literature's affective vocabulary is expansive and its instruments are narrow; the two do not belong to the same object. The systems claim competence: multimodal fusion, well-being and mood support, engagement estimation, empathy. Engagement inference already carries a survey of its own[126]. The instruments measure regard: the Godspeed questionnaire, the Robotic Social Attributes Scale, Likert batteries, system-usability scores and thematic coding of interviews (the Self-Assessment Manikin is the exception among them, recording the participant's own state rather than their regard for the robot). A study using the Geneva Emotion Wheel to measure perceived affect in human-robot interaction is careful about the distinction—it is measuring how users read the robot's state, not what the robot can read[127], and work is under way to make such instruments comparable across languages[128]. That caution appears in the literature as an argument, not a method note: work questioning whether the trust scales measure trust asks directly whether the instrument and the construct are the same thing, and concludes that the field has been treating a perception as a property[129]; the same critique has since been made of trust instruments specifically[130]. A later study of multidimensional trust reaches the same conclusion from measurement data, finding that the components users report do not reduce to the single scale usually administered[110], and a study of user personality and robot role finds the reported evaluation moving with the user rather than with the system[131]. Table 1 sets four representative constructs beside the instrument actually administered and beside the quantity that instrument records: the first column is the system's competence, the second is the participant's regard, and only the third says what was counted.

**Table 1.** Claimed constructs and measured quantities, as claimed and administered by the studies cited in Section 6.

| What the paper claims | What it administers | What that records |
| --- | --- | --- |
| Empathy | Godspeed · the Robotic Social Attributes Scale · the Self-Assessment Manikin · Likert | the user's impression of the robot's warmth and competence |
| Well-being support | the Positive and Negative Affect Schedule · the Mini-Mental State Examination and other neuropsychological tests · interviews | a change in the user, over a period the session fixes |
| Engagement estimation | single-end Likert batteries · enjoyment prediction from the model's own features | how much the user liked the session, judged once, at the end |
| Relationship | thematic analysis of a semi-structured interview | what the user says the robot was to them |

The substitution is not a technicality, because the two measurements fail differently and license different conclusions. A Likert item about how engaging the robot seemed can be answered confidently after one session by a participant who found the system pleasant and shallow; an accuracy figure for the affect the system claimed to read cannot be produced at all unless the study grounds the construct, and work that reports an interpretable intermediate step in personality recognition is the exception that proves the point[132]. The asymmetry is why the practice persists: the measure that is always available, the user's impression, is the one the field reports, while the measure that would test the claim, the construct's accuracy, requires a definition the study would have had to commit to before it ran. The literature's most careful affective work does ground it: a study of empathetic displays argues that an expression of empathy by an agent is not the same as empathy between two people, and can be deceptive as well as helpful[133]. That paper warns against the general shape of the field's affective claim: a capability asserted by the abstract, evidenced by the user's impression and never measured against the construct named. What the field's emotion models do and do not cover is itself under revision, with coverage proposed as the axis on which the models should be compared[134], while contextual information has been shown to change what a vision-language model infers[135].

The literature's most careful affective studies are the ones that avoid the substitution rather than the ones that claim most. A companion operationalises its listening behaviour as sentiment-triggered backchannels rather than as a score[136], and a benchmark fixes what theory-of-mind performance for an assistive robot means before measuring it[137]. Alongside them sit computational models of cognitive and affective perspective-taking reviewed as a construct, not as a score[138], studies that ask whether the language a robot uses to comfort is the language people use with each other[139] and work on the sympathy that a robot's mistreatment elicits from onlookers[140].

Against those, the pattern that recurs across this corpus is a system whose affective capability is announced in the title and evidenced by a Likert item. Examples are personality manipulations measured by perceived empathy and trust[141], enjoyment predicted online from dialogue behaviour[142] and empathy and self-disclosure assessed by self-report[143]. Others evaluate coaching sessions on acceptance, not on the state they set out to change[62], or implement empathy as a classifier over the interaction, not as the participant's own report of it[144]. The vocabulary keeps widening faster than the instruments. Systems now claim to make a user's emotions tangible on a robot's body[145], to regulate emotion jointly with the user[146] and to detect mind wandering from physiology and intervene[147]; others claim to motivate through live adaptation[148], to emit empathetic non-verbal cues[149] and to invite disclosure by reciprocal question-asking[150]. The constructs those terms denote are rarely the ones the study then administers. A study of conformity and trust finds the reported evaluation moving with both the group a participant is in and the robot's presentation[151]. A multi-party study examines how users judge the system in a murder-mystery game[152], and a method for tracking sentiment as a continuous arc rather than an endpoint has been proposed for long-form narrative[153]. Some of this section's studies were read from abstracts, and the instrument administered is the field an abstract most often omits; the claims above are worded at that strength (Section 12). Where the instrument is the participant's impression and the condition is social, the measurement is of the situation, not of the system.

## 7. The Computation Is Split by Function

The computation is split by function, and the hardware named in the literature is evidence of the gap rather than of its closure.

The boards that appear on the robots in this literature are microcontrollers and single-board computers: Raspberry Pi 4, 5 and Pico W, several variants of ESP32, Arduino Mega and entry-level Jetsons Nano, Xavier NX and Orin Nano. What those boards run is sensing and actuation—a camera pipeline, a microphone array, servos, a behaviour loop—and not the language model. The most economical illustration is a study of robot personality in which both robots used the same hosted speech model and the only thing 'played back on-device' is the audio the vendor's service produced: the robot is local, the voice is not[66]. A benchmark of local language models on edge devices reports what the boards this literature uses can hold[154]. A personalised vision-language system is equally explicit, using its Jetson Orin Nano for sensor interfacing and real-time communication while the vision-language model itself is described as cloud-based[82]. That division appears wherever a system description is detailed enough to show it. One companion robot's components communicate over an LTE network[155], and an animal-like companion adds conversational ability through a locally deployed language model[156]. A desktop pet robot runs on an Arduino and an ESP32-S3 and reaches its language model over the network rather than carrying one[7], and a classroom robot supports speech and gesture interaction[157]. A teaching kit documents the whole pattern, taking a reader from a bare platform to a language-model robot without ever placing the model on it[158], and a multimodal proxy robot carries Edge-AI and its IoT safety protocols on the edge tier[159].

Where the model does run locally it usually runs on something that is not the robot. A multimodal agentic workflow developed for healthcare is hosted locally on a server out of a regulatory requirement rather than by design choice, with constrained hardware noted as the condition[86]. A robotic edutainment platform places all perception and scenario management on a Linux workstation with a discrete GPU[160]. Even there the evaluation is not run on the hardware it names: the experiments used an Nvidia GPU, with the model sized to the 16 GB budget the deployment is assumed to offer[86]. The pattern recurs across this corpus: in this literature, sensing is local, cognition is not. A recent humanoid integration is a deliberate attempt to place the second half locally as well[161].

The exceptions are worth naming because they are the literature's own evidence that the rule is a choice. One study builds a small behavioural model[162], and another generates a textual response and gestures together from a small language model[52]. A third distils a large teacher into a model small enough for the board[163], and a fourth constrains a model's generation with the memory contents of a cognitive architecture[164,165]. A fifth quantizes a 13-billion-parameter model for a Furhat robot and runs it on a single GPU rather than the robot's own board, measuring a mean 1.04 s[166]. Smaller systems take the same route one component at a time: a distilled vision-language model for the perception stage[167], a pruned and quantized pose network for constrained devices[168], an edge server that accelerates a robot's speech interface on dedicated hardware[169] and a model optimised for throughput on a Raspberry Pi[170]. A dual-arm robot constrains its motion to keep it stable and avoid damaging the robot[171], and an end-user toolchain generates a social robot's behaviour from blocks[172]. Table 2 lists the three capability classes and the tier the literature runs each on, with what runs there and what that tier contributes and costs. None of these runs a conversation end to end on the robot; the systems that do were built under a different vocabulary and published outside this corpus, and they bound what the finding claims (Section 12).

**Table 2.** Capability class and execution tier, as documented in the studies cited in Section 7.

| Capability class | Tier the literature uses | What runs there | What it contributes and what it costs |
| --- | --- | --- | --- |
| Perception[56] | On the robot | A small model, a camera and a microphone | The board senses continuously and the conversation never leaves the device |
| Cognition[19] | A third-party service | A hosted model, reached over the network | The capability to hold a conversation, at the cost of the loop's timing and the whole transcript's custody |
| Expression[166] | On the robot | Synthesis and actuation, with no model of its own | A reply that is cheap to produce and immediate once the content exists; its quality is set by the voice model and the board, not by the computation |

Two cases show what it takes to break the rule, and both pay for it in capability. One system runs its back-end fully locally, and is a cognitive assistive robot, not a conversational one[111]. The other is engineered to run entirely offline in a laboratory environment, and does so by excluding the computationally intensive components outright—no speech recognition, and no unquantized language model is used at all[173]. That is the honest version of the trade, and it is close to the opposite of what the rest of the literature does. It also marks where the local tier already works: facial recognition has been demonstrated at the microcontroller scale[174]. The middle path the efficiency literature would suggest is thinner in this corpus than in the field at large, and where it is taken it is under-reported: across the systems examined, occurrences of 'quantization', 'pruning' and 'distillation' are overwhelmingly the words used in their ordinary sense—pruning a search tree, distilling themes from interview data—rather than the model-compression techniques of the same name. Where compression is genuinely used it is reported as a detail, not as the enabler it is: a multimodal system reports a distilled student at about 1% of its teacher's parameters[163].

## 8. What the Evidence Can Support

The evidence base measures first impressions while the claims are about relationships[175].

The design that recurs in this corpus recruits participants, runs a session and administers perception scales at the end of it. That design answers a question the field does not usually ask: whether people liked the robot once. Those papers claim more: what the robot supports over time—companionship, well-being, learning, relationship. A device whose defining property is that it lives with its user is being evidenced by an instrument that has no way to observe living with anyone. The finding is not this review's to claim. A structured review of language-model-enabled assistive robots in healthcare reaches it independently for that setting: the studies it surveyed concentrated on feasibility, usability, acceptability, dialogue quality and short-term engagement, while longitudinal safety and sustained value received limited attention, and it turns the point into a requirement by scoring continuity across encounters and treating single-session data as insufficient[176]. What this review adds is breadth, not priority: the pattern holds for the desk companion across education, care and the home, and not only in the clinic. Table 3 sets each design against what it can observe and what it cannot, and the literature occupies the first row.

**Table 3.** Study design and evidence horizon, as used by the studies cited in Section 8.

| Design | What it can observe | What it cannot |
| --- | --- | --- |
| One session | whether users liked the robot, and what they made of it while they were there | habituation, repair, and anything that happens after the first sitting |
| Repeated sessions | whether an effect survives the second and third sitting | what the user does between them, and why they stop |
| A field deployment | how the device sits in a routine, and who else in the room it affects | a comparison against the system it replaced, which is usually absent |

The literature's longer studies are the ones that make the difference legible, and they consistently find something the shorter ones cannot. A study tracking the same participants across sessions reports that engagement measured early does not transfer to social ability with people[177]. A companion study asking what predicts whether a user returns finds that the affective and conversational features strongly predict return[178]. A ten-week case study in a care home, working with residents, caregivers and managers together, reports effects that depend on the care context[179]. An ethnographic deployment in a daycare centre finds the robot shaping the centre's social structure[180], and an in-the-wild deployment finds the design opportunities emerge[181]. And a five-session robot-led intervention reports the themes of 560 self-disclosures[182] and a field trial in which a robot hosts bus passengers[183].

The literature contains several more of the same shape: a five-week study in retirement homes[61], a field study of what older users do with a coaching device across two countries[62] and a multi-session deployment with university students[184]. A longitudinal, adaptive well-being coaching system[185], a study that moves the analyst's attention from the child to the teleoperator who makes the sessions possible[186] and a pair of tutoring studies run in Tanzanian primary schools[187,188]. An in-home learning companion makes its long-term engagement the object of study[189]. In each case the finding is a property of the second week or the second month, and none of them is available from a single session.

The literature also contains the design work that has to happen before any of this can be measured on people. Focus groups refine what an LLM-enabled companion for older people should be before it is built[190], and a design study asks how a companion agent invites self-disclosure among older adults[191]. An acceptability and usability trial tests a language-model assistive robot[192], a study examines communication style when a robot mediates health information between family members[94], and a recommender addresses school leavers choosing a vocational programme[193]. Alongside those sit the designs that carry an outcome: work on whether expressive behaviour generated by a model raises or lowers engagement over a session[194], a model of conversational engagement whose structure is learned as a causal graph rather than assumed[195] and a child-wellbeing assessment that keeps the same instrument across repeated online contact[196]. The same pattern appears across the education and health deployments in the literature, and each reports a session or a course rather than a relationship. A classroom study asks how a language model changes the dynamics of a lesson[197], a virtual-patient simulation trains clinical reasoning[198] and an evaluation measures robot small talk on rapport and task performance[199]. A further study measures a public speaker robot's effect on audience attention[200], and a design lets end users build the interaction themselves[172].

This is not only a matter of study length. The instruments themselves assume stability: a Likert battery about perceived warmth presumes the participant has a settled view of the robot, which is precisely what the longitudinal work shows they do not. The literature is aware of the problem from the outside: its one direct methodological result is that participant behaviour differs by recruitment mode, which complicates comparison even within a single venue[201]. Section 12 states the consequence: the evidence licenses claims about first encounters, and the field's rhetoric is about what comes after.

## 9. The Critique the Literature Already Contains

The diagnosis is already in the literature; in this corpus, the practice has not followed it.

The critique this review makes is not new to the literature it reviews. A study of consumer companion robots argues that the class is built to a price and a promise its hardware cannot meet, noting that the devices are deliberately limited yet unusually expensive, and what keeps them in the home is ritual and expectation repair rather than any capability they gained[6]. What such devices promise is now an object of study in its own right, with consumer experience read against what the hardware delivers[202].

The literature's privacy work makes the design argument that a home is not a place where consent is granted once but a boundary that moves, with consequences for people who never spoke to the robot[53]. The caution is supported by the finding that loneliness itself predicts how readily a user attributes social qualities to such a device[203], and by a meta-analysis of the part vulnerability plays in trust in robots[204]. A related study measures how reliably language models recognise privacy-relevant situations and concludes they cannot be left to decide alone[205]; a typology of robot-facilitated domestic abuse shows what the design decision looks like when it is made badly[206]. A scoping review inside the literature concludes that anthropomorphising language-model conversational agents raises ethical issues[28], an inference now given a conceptual framework that separates humanlikeness as a design choice from anthropomorphism as a user-side inference[207]. And the qualitative work with older users finds a gap between users' expectations of physical presence and what is available[54]. Users of general-purpose AI companions report the same tension in their expectations of privacy and safety[208], and adolescents treat their privacy as relationally situated rather than as a setting[209]. The same class of device has been analysed as a surveillance surface as well as a companion[210].

A framework paper inside the literature argues that the field has been asking the wrong question of its robots and proposes treating one as a recommender instead[211]; another asks what the field is for at all, from a post-growth position[212]. A third audits language-model governance in social robots against cultural moral gradients and finds them not transportable[213], and a fourth sets out a risk-governance framework for deploying language-model companions in schools, which is the step the system papers do not take[214]. A design-justice study enumerates the ethical considerations the integration raises for the people who did not build it[215], including users the device was not designed for at all[216].

These are the same conclusions this review reaches, reached independently and published alongside the systems they criticise. No system paper examined here acts on them (the closest, discussed in Section 10, states the rule only in part): the studies that name the vendor are not the studies that measure the latency the vendor's round trip imposes, and the studies that measure latency are not the ones that report what leaves the device. The two halves of the argument are made by different papers, and this corpus contains no artefact in which both are true at once. That is the gap this review has been describing, and this section states it in its sharpest form: the literature knows, and the knowledge has not become a design constraint.

Why the knowledge has not become a constraint is not mysterious, and the reading offered here is that the explanation is structural rather than attitudinal. The allocation decision is made by whoever integrates the model, and what an integrator is rewarded for is a working system in a new domain, not a reported allocation; the venue that would publish the allocation is not the venue that publishes the system. The publication format compounds it: a proceedings paper, which is the form most of this corpus takes, cannot carry both a system and the evaluation the contract would ask for, and no benchmark covering the allocation exists against which either could be reported. None of this requires the field to have been careless. It requires only that no reporting convention has asked where the computation runs, and that absence is checkable, not assumed. Reporting mandates have moved practice before—CONSORT for clinical trials and PRISMA for systematic reviews were adopted because venues required them—and the mechanism was the venue's rather than any new technology's.

That absence is checkable, and it was checked. The author guidance of the venues this corpus publishes in was read in September 2026. None of it requires any of the contract's five obligations: not the ACM and IEEE guidance under which most of these papers appear, and not the instructions of Frontiers in Robotics and AI, Applied Sciences or the International Journal of Social Robotics. None asks a system paper for its measured end-to-end latency, the memory its model occupies and the board that carries it, the construct it claims and the instrument that measured it, evidence from more than one session, or what leaves the device and under what trigger. The reproducibility apparatus those venues do maintain is voluntary and aimed elsewhere: ACM's artifact review and badging, IEEE's research reproducibility guidance and the artifact tracks at HRI address the availability of code and data, not the allocation a system chose. The nearest exception is a deployment-oriented benchmark for social-robot language models[217], four pages in a companion volume, and a benchmark rather than a requirement. What is missing is still a requirement, which is something a reviewer or a venue can supply without any new technology.

## 10. A Deployment Framework and an Evaluation Contract

The field traded a property it cared about for a capability it did not want to give up, and it made the trade without saying so.

This section turns that description into something a designer can use: an explicit allocation of what runs where, and an explicit statement of what a study owes a reader when it makes a claim under each allocation. The framework is not a proposal for new technology: it is a way of deciding where the technology the field already has should run, of naming what that choice spends and of reporting it so that the next study can be compared with this one. It is a normative synthesis drawn from the literature, not a result tested against it. The tension it names is not new. Where to execute a computation a small device cannot carry is the central question of the computation-offloading literature, and the quantities that literature optimises—delay and energy—are the ones this review finds the social-robot papers spending without counting[218]. Two of the three map onto a budget below and the framework adds a third, capability, that the offloading literature does not optimise; energy is the one it optimises that the framework does not track. That literature is mature and quantitative, and the search behind this review did not reach it directly (Section 2): it was met by citation chasing, so it supplies the vocabulary here rather than the evidence. What is added here is narrower: that in this corpus the allocation is not merely suboptimal but unreported, so the first thing missing is a reporting convention rather than a better optimiser.

The place to start is that the three properties a companion robot is built for—answering immediately, keeping what it hears and being worth talking to—are not independently purchasable. They are in tension, and the tension is not general: it concentrates in a single stage of the chain. Cognition, the stage that decides what to say, is simultaneously the stage where a large model buys the most, the stage that sits on the critical path between the user's last word and the robot's first and the stage that must see the content of the conversation in order to work at all. Perception is the opposite case on two of the three: a small model can read a face or a prosodic contour locally, and the data it needs can be kept where it is sensed. Expression, once separated from cognition, is largely a rendering question and can be local by construction; its quality—naturalness, prosody and gesture timing—is set by the voice model and the board, not by where the computation ran.

The framework therefore assigns each capability class to a tier and makes the consequence explicit. Reading a user's affect, deciding what to say and producing the response are placed independently on one of three tiers—on the robot, on a server in the user's own space or with a third-party service—and each placement charges against three budgets. The latency budget is what the loop can spend before users read the pause as inattention: Section 5's working band runs from about two seconds, where a delay was registered as one, to about ten, where turn taking fails. The framework is conditioned on this band, not committed to it: the budgets in Table 4 are limits the application supplies, and the band itself is a conservative default for a companion that has no better one. The custody budget is what may leave the room, which for a companion robot includes the audio of everything the user said in it. The capability budget is two questions: whether the model fits on the board, and whether the board serves it fast enough to stay inside the latency budget. The boards this literature actually uses cannot meet the first at the precision it reports. Latency is the one budget the corpus supplies a measured band for, since the two-to-ten-second range comes from the studies in Section 5 that timed a reply; custody and capability have no such band, because each is a limit an application sets. Figure 4 lays out the three tiers and the capability classes the framework keeps separate.

Three further budgets are deliberately left out. Safety is not a property of the allocation: whether a robot may act on what it infers, and what it must do when it is wrong, is set by the application and its regulators rather than by the tier that runs the computation, so a companion that infers affect is no safer merely because the inference is local. The one safety quantity the framework asks for is a reporting one: where a system acts on a state it has inferred, it should state the confidence at which it acts and what it does when the inference is wrong, since that threshold is a design decision the tier does not supply. Energy and thermal headroom do bear on placement—a board that runs a compressed model spends power to do it and warms as it does—but they are the two budgets the corpus is thinnest on, and the offloading literature that prices them is one this review met by citation chasing rather than by search[218]. Cost runs the other way: a hosted call is metered per token and a local model is bought once, so the two tiers price differently in ways the corpus does not quantify. The framework therefore tracks the three budgets the corpus makes visible and names the three it does not, rather than presenting an incomplete ledger as a complete one.

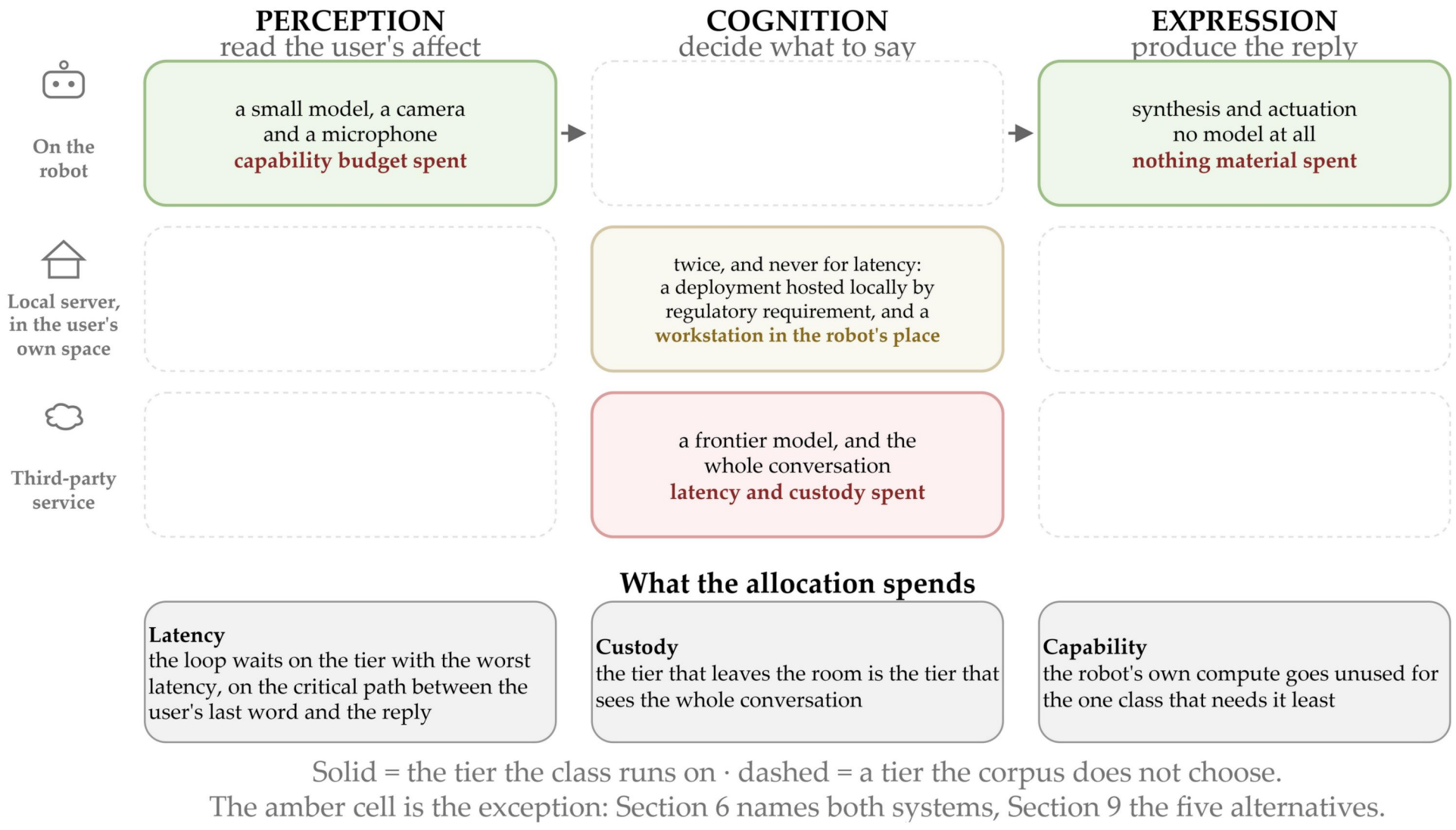

**Figure 4.** The deployment framework.

Table 4 sets out that allocation and what each placement costs. The literature's allocation is cognition to the third-party tier and perception and expression to the robot, and the framework shows why, for a companion robot, that choice most nearly fails all three budgets at once. It spends the whole latency budget on the tier with the worst latency, surrenders custody of exactly the stage that handles conversational content, and leaves the local capability unused for the task that needs it least. It is also the allocation that requires the least design work, which is the most plausible reason for its prevalence: the hosted model can be called in an afternoon, while the local alternative requires a compression step, an endpointing policy and a fallback.

**Table 4.** The allocation, the budget it spends and the tier the framework would move it to. The literature's tiers are documented in Section 7; the framework's are this review's. The recommendation assumes a comparison between tiers that the corpus has not run, and Section 11 bounds it. The latency budget's floor is anchored on a pause recorded as a delay[103], its ceiling on a wait recorded as a failure of turn taking[104]; the human turn gap it is set against comes from outside this corpus[105], which Section 2 governs. The band is an illustrative working range rather than a measured property of the class.

| Capability class | Tier the literature chose | Budget it spends | The framework's tier, and why |
| --- | --- | --- | --- |
| Perception | On the robot | Capability — a small model that fits the board and keeps up | On the robot: a small model already covers this class locally, so the remote tier buys it nothing |
| Cognition | A third-party service | Latency and custody — the stage on the critical path also sees the whole conversation | Down a tier: compress the model for a fast path and escalate only the hard turns, since this is the stage that spends both budgets |
| Expression | On the robot | None material — synthesis and actuation are local | On the robot: already local, so the only open question is which model produced the content it renders |

Applying it is a four-step procedure. First, list the capability classes a proposed system needs and the candidate tier for each. Second, for each candidate placement, fill in the three budgets with the values it implies: the milliseconds the stage adds to the loop, the conversation that leaves the device, and the memory the model needs on the board that would carry it, together with how fast the board can read it back. Third, where a filled budget exceeds the limit the application sets, move that capability down a tier—by compressing the model, by splitting the stage, or by accepting a smaller capability. Fourth, read the result against the contract in Table 5.

A single worked case makes the arithmetic concrete. A designer building a bedroom companion on an 8 GB Jetson Orin Nano and a 7-billion-parameter model finds that cognition as a remote call adds a network round trip to the loop and sends the whole transcript off the device, spending the latency and the custody budgets at once. On the board the same model does not fit: at half precision its weights alone need about 14 GB. A budget that decides the placement has to carry the KV cache and the runtime beside the weights. At four bits the weights fall to about 3.5 GB; the cache for a model of this shape adds near half a megabyte a token, a quarter of that where the attention groups its query heads; at the full rate that is a gigabyte at a two-thousand-token context and two at four thousand; and the runtime and its working buffers take about a gigabyte and a half. The whole comes to about six of the board's eight gigabytes, and to seven at four thousand tokens, which leaves the operating system little room. None of the studies examined here reports any of these quantities, though the KV cache is one of the search terms this review used (Section 2).

Fitting the model is only half the budget. Decode is bounded by memory bandwidth, and the Orin Nano reads its memory at 68 GB a second, so a board carrying 3.5 GB of four-bit weights and the gigabyte of cache they need produces at most about fifteen tokens a second, and twenty-three where the Super-mode firmware raises the rate to 102 GB a second. A two-second reply is therefore at most about thirty tokens at the lower rate and forty-five at the higher, and that before the speech recognition, the prompt processing and the speech synthesis that share the same budget are counted. Both the footprint arithmetic above and the token rates here are this review's computation from published model sizes and the board vendor's specification, not measurements reported by any study examined. Reply length, then, is itself a design variable. The second step therefore moves cognition down, because the compressed model is the one that both fits and keeps up: a local policy answers the common turns, and a remote model is kept only for the turns the local one declines, with the escalation trigger stated. The procedure does not choose the allocation for the designer; it makes each candidate allocation's spending visible before the system is built rather than after.

Run on the same system, the procedure returns a decision rather than an arithmetic exercise. The classes are perception, cognition and expression; the tiers are the board, a home server and a third-party service. Filling the budgets finds the literature's placement—cognition remote—spending the latency budget on the round trip and the custody budget on the transcript, while cognition on the board fits only once its weights are compressed from about fourteen gigabytes to three and a half. The third step then moves that capability down a tier rather than leaving it to judgement: perception and expression stay on the board, cognition is compressed onto it for the turns a small model can hold, and a home server rather than a vendor is kept for the turns it declines, with the escalation trigger stated. The fourth step states what the resulting system owes a reader: its latency as a distribution measured on the deployment hardware, the condition its clock starts under, what leaves the home and under which trigger, and the memory the compressed model occupies. The arithmetic is this review's computation, not a measurement a study reported; the choice made on it is the designer's, and under this procedure it is made at all.

Six alternatives are available, and each has a stated cost, which is what makes the framework a decision procedure rather than a preference. The first is to move cognition down a tier by compressing the model; the cost is capability on the hardest turns, and the enabling literature exists but is absent from how the systems examined here describe themselves[219,220] (Section 7). The second moves cognition only as far as the user's own network, onto a server in the home, which restores custody and most of the capability while requiring the user to run it. The third is to split cognition, keeping a small local policy for the fast path and escalating to a remote model when the turn is genuinely difficult, which preserves latency and pays in complexity and in a custody rule that must state what triggers an escalation. The fourth is to change the interaction contract, accepting that the robot acts rather than converses, which is defensible for a task robot and a loss for a companion. The fifth is to change the scenario, moving to classrooms and clinics where an adult supervises the session and the delay is administratively tolerable. A sixth is to keep the allocation and hide its cost, which is what the field trial that met the problem in a shop did. It starts the cloud request while the customer is still approaching, covers the wait with filler words and uses a local model to choose which scenes are worth the round trip[19]. Its latency is treated as a presentation problem, not as an allocation, and every budget in Table 4 is left unstated. The domains the literature serves (Section 8) suggest the field took the fifth option, largely unstated, and implemented and evaluated the sixth.

Making the trade explicit changes what a study has to report, and this is the second half of the framework: an evaluation contract that a claim under each allocation can be held to. A system that keeps cognition remote owes the reader a measured end-to-end latency on the deployment hardware, reported as a distribution rather than a single mean, together with the measurement condition—whether the clock starts at the end of the user's speech, at the model call or at the first audio out. The literature reports all three under a single word, and a reader cannot compare them. It owes the endpointing policy used to decide when the user has finished, since Section 5 shows that this single parameter decides whether users are interrupted. Separately, any system owes a statement of what leaves the device and under what trigger, whose data it is and what each person present was told, whether the tier that holds it is remote or local. A system that runs a model on the robot owes the memory that model occupies, the board that is carrying it, and the rate at which that board serves it, which is the evidence that a local tier is real, not asserted. A system that claims an affective capability owes the construct it claims and the instrument it measured with, since Section 6 shows the two have been permitted to diverge; where the instrument is a perception scale, the claim should be stated as a perception. A system that claims a relationship owes evidence from more than one session, since Section 8 shows the quantities that matter do not survive the first. Expression, once it is local, owes only the tier of the model that produced the content it renders.

None of these requirements is unusual in neighbouring fields; what this review adds is that they follow from the allocation rather than from taste, and that the literature's thinness on every one of them follows from the allocation the field chose. Table 5 states the contract as five requirements, one for each kind of claim the literature makes. Reporting conventions already exist in the adjacent literature, and this contract is narrower than any of them. The RUSH checklist, a consensus guideline for HRI user studies, asks authors for 106 items across nine domains[221], and the model-card convention from machine learning requires a system's intended use, its evaluation conditions and its limitations to be stated together[222]. Both are broader than what is proposed here, and neither covers the allocation of computation across tiers: a paper can satisfy either in full and still leave every budget in Table 4 unstated.

A community evaluation framework for social-robot foundation models proposes five evaluation dimensions and a three-tier funnel for choosing among models[223]; it selects a model rather than placing a computation, so the allocation is not one of its dimensions. A deployment-oriented benchmark has appeared alongside it: ten lightweight open models, scored for humanoid robots on instruction-following accuracy, conversational clarity, response latency and on-device feasibility[217]. That is the direction Section 13 calls for, and it is the first work in this corpus to measure latency and on-device fit rather than to name them as conditions a system ought to meet. Both the funnel and the benchmark rank models; the contract here does something a ranking cannot, which is to place a computation and state what its placement owes a reader.

Closest in kind is a healthcare-specific evaluative architecture for language-model-enabled assistive robots, which scores a system across five dimensions—communication, trustworthy deployment, embodied action, continuity and translational value—and blocks deployment on a critical failure in either of the two middle dimensions[176]. Two of those dimensions reach obligations this contract also sets: embodied action places latency among the conditions a system must be tested against, and continuity treats single-session data as insufficient. What it does not ask is where the computation runs. Its governance dimension covers consent, minimisation, retention and deletion—what may be done with data once held, rather than what leaves the device—and its action dimension names a latency threshold and not a measurement condition. A study can satisfy every convention named here, and a system can clear every gate of the closest, and the placement of the computation can still go unstated: which tier carries the model, what that model occupies on the board, what crosses the network.

The contract has one limit, and it is the first objection a reader will raise. A system built on a self-hosted or open model can meet every requirement it sets: its endpointing parameter is in its own configuration and its outbound payload is its own code. A system built on a commercial API often cannot, because the vendor does not expose its endpointing behaviour and the payload is not fully observable—and the contract does not ask such a study to report what it cannot see. It asks instead that the limit be named: which requirement could not be met, why, and what was measured in its place. A study that records that its endpointing policy is a vendor default it cannot inspect has told its reader something true and comparable; one that passes over the question has not. The bar is lower than the contract's, and worth stating: treating an unobservable tier as an unreportable one is how the gap between what this literature knows and what it reports has persisted.

**Table 5.** The evaluation contract.

| The claim | What it owes the reader |
| --- | --- |
| A hosted model answers the user | The end-to-end latency measured on the deployment hardware, reported as a distribution rather than a single mean, the measurement condition, and the endpointing policy |
| A model runs on the robot | The memory the model occupies, the board that carries it, and the rate that board sustains |
| The system reads the user's affect | The construct claimed and the instrument administered, with a perception scale reported as a perception |
| The system supports a relationship | Evidence from more than one session, and what happened between them |
| Anything leaves the device | What leaves it, under what trigger, whose data it is, and what each person present was told |

Applied to the literature, the framework reproduces its shape and predicts its blind spots; because it was derived from the same literature, that agreement is a consistency check rather than a test. The framework is a design convention, and a convention is judged by what it predicts prospectively, not by how closely it fits the corpus it came from. Three predictions follow, stated here so that a later corpus can refute them. First, allocation should migrate as on-device models improve: the tier the field uses for cognition should move down, and the share of system papers that report cognition running on the robot should rise from none here to a measurable fraction within five years of this review. Second, a study that states a complete allocation should report the budgets it implies: a system that names its model size, its board and its memory bandwidth should report a latency those figures predict, and a measured latency that neither follows from them nor is explained against them is a counterexample. Third, reporting should lead practice rather than follow it: once the convention is adopted, the endpointing policy and the outbound payload should be stated at a higher rate than in the studies examined here. The framework is falsified if none of the three occurs within the period the first names, or if a system appears that it cannot assign to a tier. It remains a normative synthesis, and no deployment outside this literature was used to test it.

The clinical deployment that excluded speech recognition and unquantized models is the fourth option taken deliberately, and it reports what it gave up. The studies that place a small model on a board while keeping generation remote are instances of the second option without the escalation rule they need. The work that distils a lightweight model[163] is the first option demonstrated on a component, not a system. No study examined here states an allocation for all three capability classes and then reports against every budget it implies.

The Furhat deployment comes closest: it reports the compression and the latency that follows from it, quantizing a 13-billion-parameter model at a little over six bits per weight to cut it from about 26 GB to 10.5 GB, and measuring the resulting system at a mean 1.04 s[166]. What the contract asks for beyond that is a short list, and none of it is a new experiment. It would state the measurement condition behind the 1.04 s, since the literature reports three conventions under the same word. It would give the endpointing policy that decided when the user had finished, name the board that carried the quantized model (the paper reports a single GPU, not the robot's own) and say what left the device, since the transcript is what the model was given. Each is a sentence the authors could have written; their absence is what leaves the allocation not merely unreported but unreadable. The compression itself is presented as a step on the way to a dialogue design rather than as the finding. That paper states the rule positively as well: its person-detection component was chosen to fit a 4 GB edge card and stayed there, while the model did not.

Table 6 performs that audit against the corpus, obligation by obligation: its first three rows take the latency obligation apart, the fourth is the custody obligation, the fifth belongs to a model placed on the robot, and the last two are the affective and the relational claims. That is the review's concrete proposal, and it is deliberately modest: not a new architecture, but a requirement that the architecture a paper chose be visible, costed and measured in the terms that made it a choice. Adopting it needs nothing new: a system paper would add three statements, the end-to-end latency with the convention behind it, the endpointing policy, and what leaves the device under what trigger. A study that has already run the system can write each one, or state why it cannot. Appendix A states the same contract as a form a study can complete, and fills it twice—for the corpus study that came closest to meeting it (Tables A3 and A4) and for the fully offline study of Section 7 (Tables A5 and A6)—so the form's use is shown against real papers rather than described.

Three things follow for a team building such a system now. Place cognition deliberately and state the placement: a remote call buys capability and spends latency and custody, a compressed local model buys custody and spends capability, so the choice is real and belongs in the design rather than in the deployment. Report the three quantities that make a local tier checkable—the memory the model occupies, the board that carries it and the rate that board serves it—and the three that make a remote tier checkable—the end-to-end latency, its measurement condition and the outbound payload. And treat an unobservable tier as a named limit rather than a silent one, since the contract asks a study to report what it could not measure rather than to pass over it.

**Table 6.** The contract audited against the corpus. The five requirements of Table 5 make seven rows here, because the latency requirement is taken apart into its measurement, its measurement condition and its endpointing policy. The rows are then grouped by placement rather than kept in Table 5's order: the obligations of a remote or hosted model first, then those of a model placed on the robot, then the two claims about the user. The denominator for every row is the system papers examined in Sections 4 to 9, and the terms are counts over that set rather than isolated examples: 'one system' is exactly one, and 'a minority' is more than one and fewer than half.

| The obligation | What the corpus shows |
| --- | --- |
| End-to-end latency on the deployment | Reported by a minority of the systems examined here, and never measured on the robot's own board: where the latency was measured, |

| The obligation | What the corpus shows |
| --- | --- |
| hardware | the model was running on hardware the robot does not carry[166], and even that latency was reported as a single mean rather than a distribution |
| The measurement condition | Not separable: a single “response time” is reported without saying whether the clock starts at the end of the user's speech, at the model call or at the first audio out |
| The endpointing policy | Configured deliberately by one system, which states its own timeouts[116]; elsewhere the threshold is a platform constant the study works around |
| What leaves the device | Stated by one system, and only as what it excluded[173]; no system paper examined here reports what it sends |
| The footprint and the rate of a model on the robot | Rarely claimed in this corpus and never reported as a tier: where compression is used it is a step toward something else[50,163], and what the compressed model then sustains on the board goes unmeasured |
| The construct behind an affective claim | Named by the studies Table 1 collects, and by few others: the abstracts advertise the competence instead |
| Evidence from more than one session | Present in the corpus, but in the studies Section 7 collects, which are not the studies making the relational claim |

Table 7 collects the conventions named here and the allocation each leaves unstated.

**Table 7.** The reporting conventions that neighbour this review, and whether each covers the allocation of computation. The values are as stated in Section 10; the benchmark measures rather than requires.

| Standard | What it requires | Covers the allocation? |
| --- | --- | --- |
| RUSH checklist[221] | 106 items across nine domains for HRI user studies | No |
| Model cards[222] | A system's intended use, evaluation conditions and limitations | No |
| Evaluation framework[223] | Five evaluation dimensions and a three-tier funnel for a model | No |
| Evaluative architecture[176] | Five dimensions, with deployment blocked on a critical middle failure | No |
| Deployment benchmark[217] | Ten models scored on accuracy, clarity, latency and on-device fit | No; it ranks, it does not place |

## 11. Discussion

The six findings are one finding. The field acquired the capability it had been missing and, in adopting it, gave up the properties that made the device worth having: it answers through a network, it thinks elsewhere, and it measures whether it was liked rather than whether it understood. Read against the three properties that define the desktop companion—availability, custody and timing—the systems in this literature support none of them by construction, and the literature says so in its own voice before this review says it.

The domain skew follows from the same allocation and is better explained by it than by ambition. If the literature were concentrated in domestic companionship the deployment failure would be a failure to deliver the product. It is instead concentrated in classrooms and care settings, where an adult is present, where sessions are scheduled and supervised, and where a remote dependency is administratively tolerable. Another explanation is available and cannot be separated from this one on the evidence here: a study run in a home is harder to approve and harder to supervise than one run in a classroom, so the settings the literature reaches are also the settings in which a study is easiest to run. That is the fourth option of the framework, and it is a reasonable engineering response; what the framework adds is the observation that it was selected rather than argued, and that the device class this review is built around is the one the evidence covers least.

This is not an argument against language models in social robots. The capability a desk-sized companion needs was, for the first decade of the field, simply unavailable, and the language model supplied it; the argument is about what should count as progress from here. Under the framework of Section 10, a study that moves a capable model onto the robot, measures its latency on that hardware and reports what leaves the device advances the field more than another application of a hosted model to a new population, and the incentive structure of conference publication currently rewards the second. The literature's own reviews make the same observation, which is why Section 9 is stated as a claim about practice rather than about knowledge.

The strongest case against the framework's preference is already in the corpus. A study that offloaded the heavy computation reports that doing so improved both the response time a user experiences and the rating they give the interaction[101]. It is not an isolated result; it is the expected one. A remote tier buys capability a small board cannot match, and the model that answers more fluently is also the one a user rates more highly, so a comparison that holds the task fixed and moves only the tier will usually favour the tier with the larger model, which is the remote one. Read as a test of this review's preference, that is a falsification of any claim that local is better for the user in general.

What the result does not establish is that the allocation the corpus chose is one a companion can afford. That study measured a system whose task was not companionship and whose deployment was not a home. It shows that a remote allocation can improve an interaction, not that it does so under the custody budget a device in a bedroom spends, and it reports the latency change without the endpointing policy or the outbound payload the contract would ask for. Where the setting is a classroom or a clinic, supervised and short, a remote tier can make the interaction smoother at no cost the study has to bear; a companion in a bedroom spends a budget the classroom study never touches. The framework's preference is therefore bounded by the result rather than contradicted by it: where an application can accept the round trip and the custody loss, a remote tier may be the better engineering, and the framework does not say otherwise.

The argument made here is narrower than a preference between tiers. It is about what a study owes its reader whichever tier it chooses, and the offloading study is the example to follow rather than the exception to argue with, because it measured the change in the loop and the change in the user and reported both. On that reading the corpus's strongest counter-evidence is not evidence against the contract; it is a study that happens to satisfy it.

The engineering to close the gap largely exists, though mostly outside the literature this review searched—which is the problem. Within the literature the components appear separately: a distilled multimodal model cut to about 1% of its teacher's parameters[163], an on-board transformer evaluated for real-time understanding[55], local generation of speech and gesture from a small model[52] and edge emotion recognition[56]. The nearest thing to an assembly is the Furhat deployment[166], and even that presents its compression as a means, not as a finding. What is missing is not the assembly but the benchmark: a paper that assembled the whole pipeline would have nothing common to report it against. That absence is the field's most valuable open contribution, and Section 10 is written so that the paper which attempts it has a vocabulary for stating what it did.

## 12. Limitations

The extraction is a reading procedure and not a measurement of the field. Where this review says a system places a model on the robot, it means the authors describe doing so; where it says a latency went unmeasured, it means none was reported. Neither statement can recover a quantity the authors chose to omit, and the findings are written as claims about what the literature establishes rather than about what the systems do. Its concentration in conference proceedings bounds this further: 143 of the 225 references are proceedings entries, 61 are journal articles and 21 are preprints, so proceedings outnumber journal articles by more than two to one. That concentration is itself part of why the thinness Section 8 describes cannot be separated from the format that produces it.

The literature was selected by one reviewer. There was no second reader and no second coder, so no agreement statistic is reported: both the set of studies discussed and the reading of each are one person's judgement, and an independent reader would move some of both. The criteria and the records they admit are stated above, so a disagreement can be located specifically rather than only suspected. What is not released is the review's own coding: the per-study record it compiled is not published, so a reader can check every claim against its cited source but cannot independently reproduce the reading that produced it. The contract of Section 10 asks a system paper to report more than this review reports about itself, and the difference is named here, not left for a reader to find. A second coder would be the first improvement: an independent reader rescreening the exports and recoding a sample would turn one person's judgement into an agreement statistic, which is what the criteria above are stated precisely enough to support.

The reading also rests on unequal evidence. Full texts were available for most of the works discussed, but some claims rest on an abstract alone, and the fields the affective findings depend on—the instruments administered and the failure modes authors describe—are exactly the fields an abstract most often omits. Claims of that kind are worded in Sections 5 and 6 at the strength an abstract supports, as what the authors report rather than as a measured quantity.

The selection is keyword-driven, and a keyword rule's yield is sensitive to its own vocabulary: across defensible variants the number of records it returns moves by more than a hundred. The marginal records therefore rest on the manual pass, and the set of studies discussed here should be read as a defensible reading of the literature rather than as the only set those queries support. The boundary matters most for the central claim: if on-device work is published under the engineering vocabulary rather than the robot one, this search would under-represent it, and the prediction of Section 10 is stated so that a later search run on that vocabulary can test it. On-device conversational systems are published under that vocabulary: a fully local dialogue pipeline deployed on a humanoid robot[224] and a conversational system integrated into a commercial social robot[225] are recent examples. That is why the finding is stated about this corpus and not about the field, and why the pattern Section 9 describes—the work that closes the gap published where the field's system papers are not—matters more than the count of studies here.

The three databases were also queried on different fields: Web of Science on the topic field, IEEE Xplore on the metadata and abstract, and the ACM Digital Library on the abstract and the full text. The retrieved set is therefore a function of each index's field coverage as well as of the literature, and a study that names its deployment only in the body of the paper is reachable through one index and not the other two.

The findings are about practice and not about effect. No instrument is shared across the literature, and pooling across well-being, engagement and empathy as if they were one outcome would be a category error—which is Section 6 stated as a limitation rather than as a result. Nothing in this review supports a claim that one system produces a larger benefit than another, and the framework of Section 10 is offered as a way of making claims comparable, not as evidence that they are. The arithmetic of Section 10 is derived, not measured: it combines a board's stated memory bandwidth with a model's parameter count and the standard KV-cache size, so it bounds what a tier can do; it does not report what any system examined here did.

The questions were fixed before the reading and the findings were written after it, and no second reader checked either, so the paper has the shape the evidence turned out to support rather than the shape a protocol would have fixed in advance. One claim in Section 9 is of a different kind and carries its own bound. That check drew on the publishers' publicly available instructions and the named conference and journal pages on 29 September 2026, not on each venue's call for papers, which can add a requirement the publisher-level guidance does not. It covers the venues this corpus publishes in rather than the field at large.

## 13. Future Directions

The gap this review describes is not primarily a technology gap. A quantized 13-billion-parameter model has already been run for a social robot at a measured mean response of 1.04 s[166], though on a single GPU rather than on the robot, and only after quantization had cut it from 26 GB to 10.5 GB. Its components each exist, and outside this corpus they have been assembled[224,225]: on-board natural-language understanding[55], distilled multimodal recognition[163], local generation of speech and gesture[52] and edge emotion recognition[56]. What does not exist is a way to report such a system's allocation, so that it can be compared with the next one; the assembly has been reported, but outside the venues that publish this field's system papers. Six directions follow, roughly in the order in which they unblock each other.

First, studies should state their allocation instead of leaving it to be inferred. Section 10 sets out what a claim owes a reader under each tier: a measured latency on the deployment hardware, reported as a distribution rather than a single mean, with its measurement condition, the endpointing policy, and the trigger under which anything leaves the device. Each of those obligations already exists in neighbouring fields; the literature is thin on them less because they are hard than because nothing requires them. That expectation is something reviewers and venues can create without any new technology.

Second, the field needs a benchmark for the deployment contract rather than another application. The requirement is not new hardware but a task suite, a reference hardware ladder and a reporting schema: a specified conversational workload—a fixed turn, a fixed response length, a fixed endpointing policy—run at named quantizations on named boards, reporting end-to-end latency, the memory the model occupies on the board and the rate that board sustains, and what leaves the device. Section 7 shows why the literature is thin on each of those numbers: a paper that assembles a local system today has no common task against which to report it and no venue that treats the reporting as a result. The first entries in this direction have appeared and are partial: the benchmark of Section 10 scores ten models on latency and fit rather than on the allocation[217]. What would let two such benchmarks be compared—a common task, a reference hardware ladder and a custody statement—is still missing, and Table A2 is a form for it.

Third, the trade should be measured on the user rather than asserted. No study examined here runs the same interaction on a local and a remote tier and reports the difference. The comparison is not hard to design: the same task, the same agent and the same population, with the allocation varied and the latency held at its two natural values, scored on the instruments the literature already administers. Until that is done, the claim that a local tier costs something a user can feel is an inference from the latency literature rather than a finding, and the longitudinal designs Section 8 calls for are the way to settle whether the cost survives contact with use.

Fourth, the capability wall should be mapped rather than assumed. The literature names the hardware it uses[55,166,173] but says very little about where, on each device, a conversational system stops working. A study that walks the boundary—holding the task fixed while the memory budget falls and the achievable rate with it, and reporting which conversational functions fail first, at what quantization, and at what cost in response quality—would convert a working assumption into a design rule, and would tell a designer whether the local tier is reachable for the capability the application actually needs.

A fifth direction concerns custody, which the literature discusses far more often than it measures. What a robot may send, to whom, and under what trigger is a design parameter that is almost never reported, and the work that benchmarks whether models recognise privacy-relevant situations shows why it cannot be left implicit[205]. Whose data it is, and whether the people it belongs to agreed to be perceived at all, is asked less often still: a companion that shares a room perceives people who never spoke to it. What happens to what has already been sent is missing from the same accounts: how long a vendor retains it, under what terms it may be used, and what the study's own appliance keeps once the session ends. A local tier is not exempt from that last question: a companion that stores its conversations on the robot or in the home has moved the problem rather than answered it. The literature's privacy work already treats the home as a boundary that moves rather than a setting that holds[53], and names the device itself as a surveillance surface, not only a companion[210]. A reporting convention here would be cheap and would make the privacy claims of the next generation of systems checkable, not aspirational. A hybrid that answers locally and escalates the hard turns to the cloud sharpens the question the third direction of Section 10 raises but does not settle: the trigger is itself a privacy event, and the user is usually unaware which turn crossed it. A local tier does not remove that boundary; it moves the moment at which it is crossed, and the moment deserves to be reported as plainly as the data that crosses it.

A sixth direction concerns data rather than method. Every benchmark above presumes a task and every task presumes a corpus, and the field has no shared one: real human-robot dialogue turns, in more than one language and setting, released so that two systems can be run against the same inputs. Its absence is why the local-versus-remote comparison of the third direction has not been run and why the benchmark of the second has nothing common to score. A public multimodal dialogue resource for social robots would take longer to build than any single system and would unblock more than one.

## 14. Conclusions

Between 2023 and 2026 social robotics adopted large language models wholesale, and kept the properties it had designed for only in the abstract. None of this is hidden: the literature's own papers say it, in the same venues as the systems they criticise.

The finding is not that the field chose badly. A desk-sized companion had lacked the capability for a decade, and the language model supplied it. The finding is that acquiring it did not prompt the work of putting it on the device, and that the evidence practices did not tighten as the claims grew. The trade was made implicitly, which is why it has been hard to argue with.

This review's contribution is to make that trade explicit and decidable. Its findings state what the field built and what it costs; its framework states where each capability can run, what each placement spends and what a study owes a reader in return. The robot the framework points to—dialogue, affect perception and expression all local, at conversational latency—is not an engineering impossibility. Its components appear in the literature, though never assembled into one system.

What stands in the way is a decision as much as a capability: what a system paper is expected to report. A system paper is not expected to state where its computation runs: no venue this corpus publishes in treats such a statement as a result in its own right. Adopting that expectation would move the field further than any further application of a hosted model, and it requires no new technology, only the vocabulary this review supplies and the reporting form in Appendix A. The task is therefore not to invent a new model but to change what a system paper must report. The form in Appendix A is written so that it doubles as a checklist: a reviewer or an editor can hold a system paper against its rows without new instrumentation, which is the shortest path from this argument to a change in what the field reports.

### Author Contributions

Conceptualization, Z.Y. and J.D.; methodology, Z.Y. and J.D.; software, Z.Y.; validation, Z.Y. and J.D.; formal analysis, Z.Y.; investigation, Z.Y. and J.D.; data curation, Z.Y.; writing—original draft preparation, Z.Y.; writing—review and editing, J.D., Z.Y.; visualization, Z.Y.; supervision, J.D. All authors have read and agreed to the published version of the manuscript.

**Funding:**

This research received no external funding.

**Institutional Review Board Statement:**

Not applicable.

**Informed Consent Statement:**

Not applicable.

**Data Availability Statement:**

Not applicable. This critical review generated no new primary data; the studies it reads are public and cited, and the search that identified them is stated in Section 2.

**Conflicts of Interest:**

The authors declare no conflicts of interest.

# Appendix A

The evaluation contract of Section 10 is stated as prose in Table 5 and audited against the corpus in Table 6. Both describe what a study owes; neither is a form a study can complete. The two tables below are that form. Table A1 states the allocation, which the contract requires be given before any obligation is reported. Table A2 lists the seven obligations Table 6 audits, for a system paper to fill in. A row may be left blank only with the reason stated, in the terms Section 9 uses: a requirement that could not be met because the tier holding it is not observable is itself the thing to report. The form has one limit that decides how many rows a real study can fill, and it is restated here so the appendix stands on its own: a system built on a commercial API often cannot complete the endpointing and custody rows, because the vendor exposes neither its turn-end logic nor the full outbound payload (Section 10). The form does not ask for what cannot be seen; it asks that the limit be named, so an unobservable tier is recorded rather than passed over.

**Table A1.** The allocation, stated per capability class. Tiers: on the robot; on a server in the user's own space; with a third-party service.

| Capability class | Tier | Why this tier |
| --- | --- | --- |
| Reading a user's affect (perception) | | |
| Deciding what to say (cognition) | | |
| Producing the response (expression) | | |

**Table A2.** The evaluation contract as a reporting form. A row may be left blank only with the reason stated. Two blank labels are distinguished throughout: 'not applicable' means the study makes no such claim and the row does not arise; 'not reported' means the study should report the quantity and does not.

| Obligation | What the contract requires | Value reported | Where stated |
| --- | --- | --- | --- |
| End-to-end latency on the deployment hardware | The measured latency, and the hardware it was measured on. | | |
| The measurement condition | Whether the clock starts at the end of the user's speech, at the model call or at the first audio out. | | |
| The endpointing policy | The silence threshold or turn-end rule, and whether it was configured or inherited from a platform. | | |
| What leaves the device | What is sent, under what trigger, whose data it is, and what each person present was told. | | |
| The footprint and the rate of a model on the robot | The memory the model occupies, the board that carries it, and the rate at which that board serves it. | | |
| The construct behind an affective claim | The construct claimed and the instrument administered; a perception scale reported as a perception. | | |
| Evidence from more than one session | The number of sessions, their spacing, and what happened between them. | | |

The gap the contract measures is easier to see than to state. Applying the two forms to the study that came closest to meeting them—the Furhat deployment of Section 10, in which a 13-billion-parameter model was quantized to run on a single GPU[166]—fills the allocation form and part of the obligation form, and leaves the rest blank with a reason. Tables A3 and A4 are that worked example. Tables A5 and A6 apply the same two forms to a study at the opposite corner: the physical-assessment robot of Section 7[173] runs entirely offline and meets the custody obligation by construction, at the price of the conversation. Read together, the two bracket the design space—one keeps the conversation and states the allocation only in part, the other gives up the conversation and states it fully.

**Table A3.** The allocation form of Table A1, filled for the study that came closest to the contract[166]. Tiers are as in Table A1.

| Capability class | Tier | Why this tier |
| --- | --- | --- |
| Reading a user's affect (perception) | On the robot | Person detection and speech recognition run on the robot; the system claims no affective inference, so none is placed. |
| Deciding what to say (cognition) | On a server in the user's own space | The quantized 13-billion-parameter model runs on a single GPU rather than on the robot; the paper does not say where that GPU sits, which is itself the kind of gap the contract names. |
| Producing the response (expression) | On the robot | Text to speech is provided by the robot platform. |

**Table A4.** The obligation form of Table A2, filled for the same study[166]. The blanks are the point of the form rather than a defect in the paper: even the closest study leaves the measurement condition, the endpointing policy and the outbound payload unstated.

| Obligation | What the contract requires | Value reported | Where stated |
| --- | --- | --- | --- |
| End-to-end latency on the deployment hardware | The measured latency, and the hardware it was measured on. | 1.04 s for the language model alone (SD 0.41; 0.34–1.89 s) and 1.57 s for the whole system (SD 1.02; 0.46–4.98 s) | Stated as a mean response time measured in a real environment; the hardware is named as a single GPU. |
| The measurement condition | Whether the clock starts at the end of the user's speech, at the model call or at the first audio out. | Not stated | The two figures are separated by the stages they include, not by a stated convention; the paper does not say where the clock starts. |
| The endpointing policy | The silence threshold or turn-end rule, and whether it was configured or inherited from a platform. | Not stated | Turn-taking is handled by the platform's speech recognition; no silence threshold is given. |
| What leaves the device | What is sent, under what trigger, whose data it is, and what each person present was told. | Not stated for the deployed system | The language model ran locally; a hosted API is reported for generating training data, not for inference. |
| The footprint and the rate of a model on the robot | The memory the model occupies, the board that carries it, and the rate at which that board serves it. | Reported for the host, not the robot: 13B parameters at 6 bits per weight, cut from about 26 GB to 10.5 GB, at about 100 tokens/s | Stated as the compression step and its measured rate, on a single GPU. |
| The construct behind an affective claim | The construct claimed and the instrument administered; a perception scale reported as a perception. | Not applicable | The system makes no affective claim. |
| Evidence from more than one session | The number of sessions, their spacing, and what happened between them. | Not applicable | The system makes no relational claim. |

**Table A5.** The allocation form of Table A1, filled for the physical-assessment robot of Section 7[173]. The study meets the custody obligation by construction and does so by excluding speech recognition.

| Capability class | Tier | Why this tier |
| --- | --- | --- |
| Reading a user's affect (perception) | On the robot and a local workstation | Video is captured on the robot and processed on a workstation for the physical tests; the system infers no affect. |
| Deciding what to say (cognition) | On a server in the user's own space | Assessment logic runs on an on-premise server; a locally run quantized multimodal model is being introduced, and an unquantized language model is excluded by design. The model is not on the robot. |
| Producing the response (expression) | On the robot | The robot presents the test protocol through its own interface and guides the user through it. |

**Table A6.** The obligation form of Table A2, filled for the same study[173]. Its fourth row is the one obligation in either worked example that a study fully meets without qualification.

| Obligation | What the contract requires | Value reported | Where stated |
| --- | --- | --- | --- |
| End-to-end latency on the deployment hardware | The measured latency, and the hardware it was measured on. | Not reported | The system is assessed for measurement accuracy against a human evaluator, not for end-to-end latency; no timing of the reply is given. |
| The measurement condition | Whether the clock starts at the end of the user's speech, at the model call or at the first audio out. | Not applicable | No latency is reported, so no measurement condition is set. |
| The endpointing policy | The silence threshold or turn-end rule, and whether it was configured or inherited from a platform. | Not applicable | The system runs no speech recognition, so it has no spoken turn to endpoint. |
| What leaves the device | What is sent, under what trigger, whose data it is, and what each person present was told. | Nothing leaves the device | The system is engineered to run entirely offline, on a network detached from external networks, with all storage and processing on-premise. |
| The footprint and the rate of a model on the robot | The memory the model occupies, the board that carries it, and the rate at which that board serves it. | Reported only as a placement, not as a quantity | The model runs on a lab workstation rather than on the robot; its memory footprint and serving rate are not given. |
| The construct behind an affective claim | The construct claimed and the instrument administered; a perception scale reported as a perception. | Not applicable | The system makes no affective claim. |
| Evidence from more than one session | The number of sessions, their spacing, and what happened between them. | Not applicable | The system makes no relational claim. |